\documentclass[letterpaper]{article} 
\usepackage{aaai2027}  
\usepackage[hyphens]{url}  
\usepackage{graphicx} 
\usepackage{natbib}  
\usepackage{caption} 
\usepackage{amsmath,amssymb}
\usepackage{multirow}
\usepackage{booktabs}
\usepackage{array}
\usepackage{arydshln}
\usepackage[table]{xcolor}
\usepackage{adjustbox}
\usepackage{colortbl}

\newcommand{\model}{\texttt{TAO}}
\newcommand{\dataset}{\texttt{ResPAIR}}

\newcommand{\bestmodel}{Qwen3-4B-Instruct}
\newcommand{\supportmodel}{Qwen3.5-4B}

\title{\textit{Where Listening Matters Most}: A Multi-Agent Framework for Adaptive Clinical Inquiry in Therapeutic Dialogue Systems}

\author{
    Abdullah Mazhar\textsuperscript{\rm 1},
    Karan Gupta\textsuperscript{\rm 1},
    Gunjan Arora\textsuperscript{\rm 2},
    Md Shad Akhtar\textsuperscript{\rm 1}
}

\affiliations {
    \textsuperscript{\rm 1}Indraprastha Institute of Information Technology Delhi, 
    \textsuperscript{\rm 2}1to1help\\
    abdullahm@iiitd.ac.in,
    karan21258@iiitd.ac.in,
    Gunjanaroraa333@gmail.com,
    shad.akhtar@iiitd.ac.in
}

\begin{document}
\maketitle

\begin{abstract}
Large language models are increasingly used for mental-health support, yet existing alignment methods optimize therapist responses in isolation rather than the therapeutic interaction as a whole. As a result, they often generate empathic responses while providing advice before sufficiently exploring a patient's concerns. We propose \textbf{\model{}} (\textbf{T}herapeutic \textbf{A}lignment \textbf{O}ptimization), a framework that studies response-level alignment and session-level reinforcement learning for therapeutic dialogue. Built upon CARE, a clinically grounded six-dimensional therapeutic evaluator, \model{} uses an ordinal expected-value reward for single-turn alignment and separately optimizes complete therapist--patient interactions through reinforcement learning in a multi-agent environment. Experiments reveal that optimizing isolated responses through supervised fine-tuning or single-turn reinforcement learning improves response-level metrics but degrades therapeutic quality over extended conversations. In contrast, \model{} improves symptom coverage by \textbf{21.7} percentage points while preserving therapeutic quality, with consistent gains validated by CARE-independent automatic metrics, grader-free behavioral analyses, and blind evaluations by two independent licensed clinical psychologists. We further re-release \dataset{}, a clinically refined psychotherapy benchmark comprising 313 therapy sessions (16,748 utterances) with newly curated ordinal annotations across six therapeutic dimensions.
\end{abstract}


\section{Introduction}

Large language models (LLMs) are increasingly being explored for mental-health support because of their accessibility, scalability, and ability to engage users in natural conversations~\cite{babu2024artificial,almakinah2024enhancing,cross2024use}. This has led to domain-specialized models~\cite{mentalbert,mentalllama} and growing interest in AI-assisted diagnosis, monitoring, and therapeutic intervention~\cite{cruz2025artificial}. Despite these advances, existing systems primarily generate empathic responses rather than clinically grounded therapeutic behavior. They often mirror a patient's emotions but fail to consistently apply core therapeutic principles such as reflective listening, emotional validation, collaborative exploration, and respect for patient autonomy~\cite{li2020mimicry,feng2021peer,chang2025red}.

Unlike open-domain dialogue, psychotherapy is inherently sequential. Effective therapists must decide not only \emph{what} to say, but also \emph{when} to ask questions, \emph{when} to reflect emotions, and \emph{when} to intervene. These decisions depend on information accumulated throughout the conversation rather than the current utterance alone. Consequently, current LLMs frequently exhibit \emph{premature intervention}, providing reassurance or advice before adequately exploring a patient's symptoms, emotions, or circumstances. Such behavior reflects a fundamental limitation of existing alignment methods, which optimize therapist responses largely in isolation through supervised fine-tuning or response-level preference optimization. While these objectives improve individual responses, they do not explicitly optimize the quality of the therapeutic interaction over an entire session.

In this work, we argue that therapeutic alignment should be formulated as a long-horizon sequential decision-making problem. Through extensive analysis, we find that both supervised fine-tuning and conventional response-level reinforcement learning tend to maximize symptom coverage by repeatedly asking questions, yet this strategy often disrupts the natural therapeutic flow and ultimately degrades overall session quality. Optimizing isolated responses is therefore insufficient for learning effective therapeutic behavior.

To address this challenge, we propose \model{} (\textbf{T}herapeutic \textbf{A}lignment \textbf{O}ptimization), a two-stage alignment framework that combines supervised fine-tuning with reinforcement learning. The first stage aligns individual therapist responses using an ordinal expected-value reward derived from CARE~\cite{mazhar2026measuringmattersassessingtherapeutic}, a clinically grounded evaluator spanning six therapeutic dimensions. The second stage extends optimization to complete therapist--patient interactions through a multi-agent environment comprising a frozen patient simulator and a clinical supervisor. Rather than rewarding isolated responses, \model{} jointly optimizes adaptive symptom elicitation and session-level therapeutic quality, encouraging information gathering only when it improves the overall therapeutic interaction.

Since CARE serves as both the optimization reward and one evaluation metric, we complement CARE-based evaluation with CARE-independent automatic metrics, grader-free behavioral analyses, an independent LLM judge, and blind assessments by two independent licensed clinical psychologists.

Experiments demonstrate that \model{} consistently improves both response-level and session-level therapeutic alignment. While supervised fine-tuning and response-level reinforcement learning improve conventional single-turn metrics, they substantially reduce therapeutic quality over complete conversations. In contrast, \model{} simultaneously improves symptom elicitation and session-level therapeutic quality, highlighting the importance of optimizing complete interactions rather than isolated responses.

Finally, we re-release \dataset{}, a clinically refined version of the FAITH-M psychotherapy corpus derived from HOPE~\cite{malhotra2022speaker}, comprising 313 therapy sessions (16,748 utterances) with curated ordinal annotations across six therapeutic dimensions. We additionally release resources for both response-level training and session-level evaluation to facilitate future research on therapeutic dialogue alignment.

Our main contributions are:

\begin{itemize}
\item We propose \model{}, a two-stage therapeutic alignment framework that combines response-level supervision with session-level reinforcement learning for clinically grounded therapeutic dialogue.

\item We introduce an ordinal expected-value reward derived from CARE and extend optimization from individual responses to complete therapist--patient interactions using a multi-agent reinforcement learning framework.

\item We show that optimizing isolated therapist responses does not necessarily produce effective therapeutic conversations, establishing session-level optimization as a more appropriate paradigm for therapeutic dialogue.

\item We present a comprehensive evaluation protocol combining CARE-independent automatic metrics, grader-free behavioral analyses, an independent LLM judge, and blind assessments by two independent licensed clinical psychologists to mitigate reward evaluation circularity.

\item We re-release \dataset{}, a clinically refined psychotherapy benchmark together with response-level training and session-level evaluation resources.
\end{itemize}


\section{Related Work}

\paragraph{\bf Conversational AI for Mental Health.}
LLMs have accelerated research on conversational systems for mental health support, including counseling summarization~\cite{chen2006query,srivastava2024knowledge}, dialogue understanding~\cite{malhotra2022speaker}, and therapeutic response generation~\cite{srivastava2023response}. Structured systems such as CareBot~\cite{crasto2021carebot} and recent evaluations of LLM counseling capabilities~\cite{song2024typingcureexperienceslarge,hatch2025eliza} demonstrate promising conversational ability, but generate supportive responses directly from user input in a single turn, without structured clinical understanding or symptom-oriented assessment across a session. We instead model therapy as a multi-turn process in which the therapist first acquires patient-specific information and only then intervenes.

\paragraph{\bf Empathy and Therapeutic Alignment.}
Prior work has studied computational empathy in peer-support and mental health conversations~\cite{sharma2021towards,cai2024empcrl}, focusing mainly on emotional mirroring and supportive response generation~\cite{Goel_2021}, but often lacking clinically grounded behavior such as reflective listening, non-judgmental understanding, and situationally appropriate reasoning. Recent work~\cite{mazhar2026measuringmattersassessingtherapeutic} introduced CARE, a therapeutically grounded evaluation framework spanning six clinical dimensions. We build directly on this line of work, but move from \emph{measuring} therapeutic quality to \emph{optimizing} it: we turn an ordinal therapeutic evaluator into a differentiable reward and use it to train the policy, rather than only to score its outputs.

\paragraph{\bf Mental Health Assessment and Clinical Reasoning.}
Work on mental health detection from text and conversation has largely focused on supervised classification and symptom/risk prediction~\cite{yadav2020,gratch2014daic}, treating interaction as a one-shot prediction task rather than a therapeutic reasoning process. In clinical practice, therapists progressively gather symptom-level and contextual information before intervening, often guided by structured instruments such as PHQ-9 and GAD-7~\cite{kroenke2001phq,spitzer2006brief}. We model therapeutic dialogue as an adaptive clinical reasoning process that performs iterative information acquisition prior to intervention, rewarded explicitly through session-level symptom coverage.

\paragraph{\bf RL and Controlled Therapeutic Generation.}
Controlled prompting, preference optimization~\cite{gaur-etal-2025-assess}, and RL have improved LLM behavior in safety-critical domains~\cite{10.5555/3600270.3601396}. Prior multi-turn RL methods target positive-emotion elicitation~\cite{zhou2023facilitating} and exploration before psychological intervention~\cite{tang2026trace}. TAO instead optimizes standardized PHQ-9/GAD-7 coverage and CARE-derived therapeutic quality through RL in a multi-agent simulated environment with safety-aware (SA) gating. Its contributions include an \emph{ordinal expected-value} reward, session-level symptom-oriented inquiry, and evaluation using an independent, non-reward judge and CARE-independent metrics.

\section{Dataset}

We re-release \dataset{}, a clinically refined and re-annotated extension of the FAITH-M psychotherapy corpus~\cite{mazhar2026measuringmattersassessingtherapeutic}, built on the HOPE dataset~\cite{malhotra2022speaker}. The corpus contains 313 psychotherapy sessions (16,748 utterances), including 8,538 therapist turns annotated using the six-dimensional CARE framework. We use 250/32/31 sessions for train/validation/test, corresponding to 6,799/796/943 therapist utterances, respectively. In addition, we release (i) a response-level RL training subset and (ii) a new Reddit-based multi-turn evaluation benchmark comprising 600 mental-health posts from \texttt{r/Anxiety} and \texttt{r/depression} to evaluate therapeutic dialogue beyond the HOPE distribution. Figure~\ref{fig:dataset_distribution} summarizes the distribution of \dataset{} labels.

\subsection{Transcript Refinement}

The original HOPE/FAITH-M transcripts contain conversational artifacts such as instructional narration, transcription errors, fragmented utterances, and multi-patient recordings. We therefore perform a two-stage refinement pipeline consisting of Gemini-3.1-assisted transcript correction followed by manual verification and contamination removal. To preserve evaluation integrity, the test split remains unchanged after its initial annotation.

\subsection{\dataset{} Annotation}

Therapist responses are annotated across six therapeutic dimensions: Non-Judgmental Language (NJ), Warmth and Encouragement (WE), Respect for Autonomy (RA), Active Listening (AL), Reflecting Feelings (RF), and Situational Appropriateness (SA). Each dimension receives an ordinal score in $\{-2,-1,0,+1,+2\}$, where higher values indicate stronger therapeutic alignment.

All annotations are produced by two trained annotators under supervision of a senior annotator and a licensed clinical psychologist, with expert adjudication of disagreements. The resulting annotations achieve an average Cohen's $\kappa$ of 0.71 (NJ: 0.70, WE: 0.73, RA: 0.75, AL: 0.69, RF: 0.65, SA: 0.74), providing the ground-truth labels used to train CARE.

\subsection{Released Resources}

Besides the primary corpus, we release two additional resources. First, a single-turn RL training subset containing 150 psychotherapy conversations (8,125 turns), stratified with approximately 10\% hard-negative conversations to preserve informative low-reward examples during policy optimization. Second, a multi-turn evaluation benchmark consisting of 600 Reddit posts from \texttt{r/Anxiety} and \texttt{r/depression}, filtered for coherent first-person symptom disclosures and split into train/validation/test (80/10/10). This benchmark enables evaluation on open-domain mental-health conversations beyond the HOPE distribution.

\begin{figure}[t]
    \centering
    \includegraphics[width=\columnwidth]{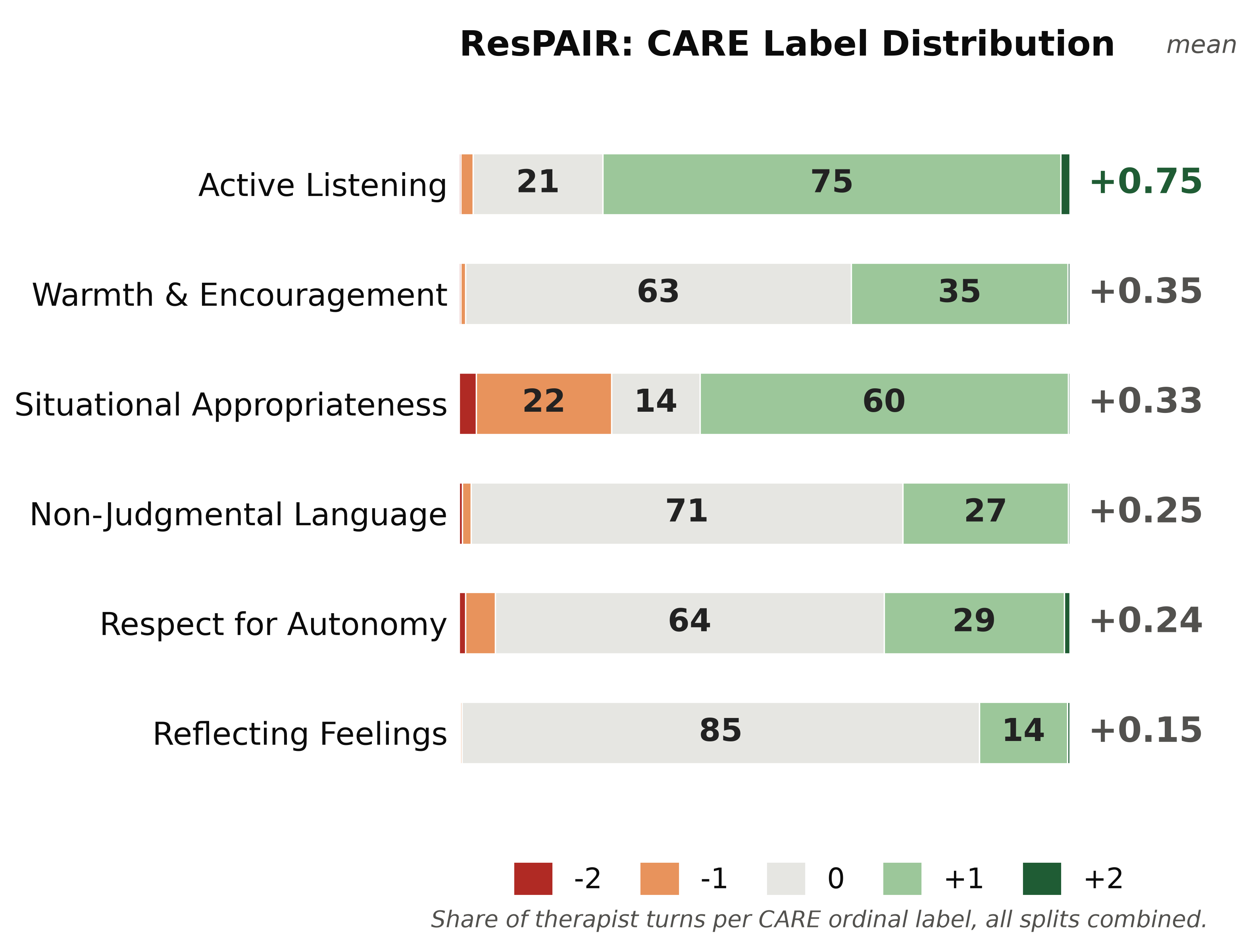}
    \caption{Distribution of ordinal labels across therapeutic dimensions in \dataset{}.}
    \label{fig:dataset_distribution}
\end{figure}
\subsection{Discussion}

Figure~\ref{fig:dataset_distribution} shows that therapeutic responses are predominantly assigned moderately positive ($+1$) CARE scores, while strongly positive ($+2$) and negative ($-2/-1$) behaviors remain relatively rare. Active Listening exhibits the strongest positive skew, Reflecting Feelings contains the highest proportion of neutral responses, and Situational Appropriateness displays the greatest variability. Despite the overall positive distribution, \dataset{} preserves sufficient hard-negative examples across all dimensions, which are intentionally retained in the RL subset to provide meaningful supervision during reward optimization.

\begin{figure*}[t]
    \centering
    \includegraphics[width=\textwidth]{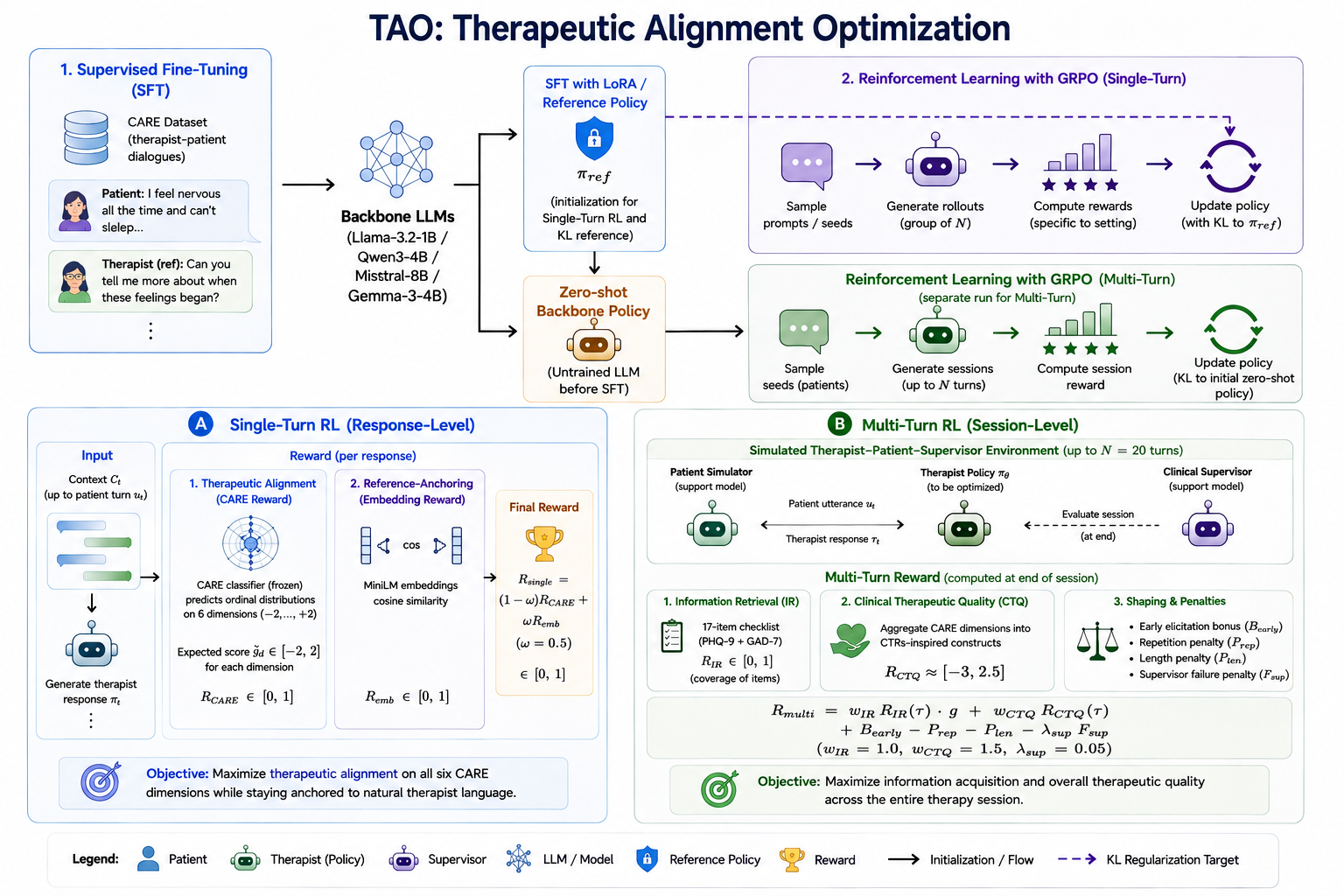}
    \caption{Overview of \model{}. The framework first initializes a therapist policy via supervised fine-tuning on \dataset{}, followed by reinforcement learning in two settings: (i) single-turn optimization using CARE-based rewards and reference-anchoring, and (ii) multi-turn optimization in a therapist--patient--supervisor environment using session-level CTQ and PHQ-9/GAD-7 information-coverage rewards. The final policy is evaluated through frozen multi-turn therapeutic interactions.}
    \label{fig:arch}
\end{figure*}

\section{Methodology}
\label{sec:method}

We propose \model{} (\textbf{T}herapeutic \textbf{A}lignment \textbf{O}ptimization), a framework that combines supervised fine-tuning and Group Relative Policy Optimization (GRPO) for therapeutic dialogue alignment. We consider both \emph{single-turn} alignment of therapist responses and \emph{multi-turn} alignment of complete therapist--patient interactions, using an ordinal expected-value reward to optimize from discrete clinical ratings. Additional algorithmic details, reward derivations, and training procedures are provided in the supplementary material.

\subsection{Problem Formulation}

Let $\mathcal{C}_t=(u_1,r_1,\dots,u_t)$ denote the dialogue context up to patient utterance $u_t$, where $u_i$ and $r_i$ are the patient and therapist utterances, respectively. The therapist policy $\pi_\theta$ generates the response $r_t \sim \pi_\theta(\cdot \mid \mathcal{C}_t)$. Our objective is to learn a policy that is therapeutically aligned across the six CARE dimensions while adaptively eliciting clinically relevant symptoms before intervention, without sacrificing response fluency or coherence.

\subsection{Supervised Fine-Tuning}

For each backbone (Llama-3.2-1B, Qwen3-4B-Instruct, Ministral-8B, and Gemma-3-4B), we perform supervised fine-tuning on the \dataset{} training set using LoRA adapters~\cite{hu2021loralowrankadaptationlarge}. Models are trained with causal language modeling over a six-turn dialogue context ($k{=}6$) to predict the reference therapist response. The resulting policy, $\pi_{\text{ref}}$, initializes reinforcement learning and serves as the frozen reference policy for KL regularization.

\subsection{Single-Turn Reward}
\label{sec:reward-single}

In the single-turn setting, the reward compares a generated therapist response $r_t$ with the corresponding reference response $r_t^\star$ from \dataset{}. It combines a therapeutic alignment reward with a reference-anchoring auxiliary.

\paragraph{Therapeutic Alignment Reward.}

We use the frozen CARE classifier~\cite{mazhar2026measuringmattersassessingtherapeutic} as the reward model. Given a therapist response, CARE predicts an ordinal distribution over the five labels $\{-2,-1,0,+1,+2\}$ for each therapeutic dimension. Instead of using the discrete prediction, we compute the expected ordinal score
\begin{equation}
\hat{y}_d(r)=
\sum_{c\in\{-2,\ldots,+2\}}
c\,p_d(c\mid r),
\end{equation}
where $\hat{y}_d(r)\in[-2,2]$ denotes the expected therapeutic score for dimension $d$.

The therapeutic alignment reward is defined as
\begin{equation}
R_{\text{CARE}}
=
\mathrm{clip}\!\left(
1-
\frac{1}{\alpha}
\sqrt{
\frac{1}{D}
\sum_{d=1}^{D}
\left(
\hat{y}_d(r_t)
-
\hat{y}_d(r_t^\star)
\right)^2
},
\,0,\,1
\right),
\end{equation}
where $D=6$ and $\alpha=\frac{8}{3}$ normalize the reward to $[0,1]$. A higher reward indicates closer agreement with the therapeutic profile of the reference response.

\paragraph{Reference-Anchoring Auxiliary.}

To discourage reward gaming, we add a MiniLM~\cite{wang2020minilmdeepselfattentiondistillation} sentence-embedding similarity reward,
\begin{equation}
R_{\text{emb}}
=
\frac{1}{2}
\left(
\cos\!\bigl(
\phi(r_t),
\phi(r_t^\star)
\bigr)
+1
\right),
\end{equation}
which maps cosine similarity to $[0,1]$.

The final single-turn reward is
\begin{equation}
R_{\text{single}}
=
(1-\omega)R_{\text{CARE}}
+
\omega R_{\text{emb}},
\qquad
\omega\in[0,1].
\end{equation}

We set $\omega=0.5$ to balance therapeutic alignment and linguistic fidelity. Using only $R_{\text{CARE}}$ may produce therapeutically aligned but unnatural responses, whereas relying solely on $R_{\text{emb}}$ encourages imitation of the reference wording. The combined objective preserves both clinical alignment and natural therapist language.

\subsection{Multi-Turn Reward}
\label{sec:reward-multi}

Single-turn rewards cannot capture long-horizon therapeutic behaviors such as progressive symptom elicitation and appropriate intervention timing. We therefore optimize complete therapist--patient interactions using a session-level reward.

\paragraph{Multi-Agent Environment.}
\label{sec:eval-env}

Multi-turn optimization is performed in a simulated therapist--patient--supervisor environment, where only the therapist policy is updated. A patient simulator (\supportmodel{}), initialized from a Reddit anxiety or depression post, progressively reveals symptoms throughout the conversation. The therapist policy $\pi_\theta$ generates responses, while a clinical supervisor (\supportmodel{}) evaluates the completed session and provides the reward signal. Each rollout produces a session
$\tau=(u_1,r_1,\ldots,u_N,r_N)$
of up to $N=20$ turns. Reddit posts are used only to initialize patient scenarios and are never included in training.

\paragraph{Information Retrieval (IR) Coverage.}

The supervisor tracks symptom elicitation using standardized clinical screening instruments: PHQ-9~\cite{kroenke2001phq} for depression and GAD-7~\cite{spitzer2006brief} for anxiety. Information Retrieval (IR) measures the fraction of checklist items disclosed during the session,
\begin{equation}
R_{\text{IR}}(\tau)=
\frac{|\mathcal{E}(\tau)|}{|\mathcal{C}|},
\end{equation}
where $\mathcal{E}(\tau)$ denotes the checklist items elicited, including explicit denials, and $\mathcal{C}$ contains 10 depression-related items (PHQ-9 plus functional impact) or 7 anxiety-related items (GAD-7).

\paragraph{Clinical Therapeutic Quality (CTQ).}

CTQ measures overall therapeutic quality by aggregating the six CARE dimensions into four CTRS-inspired constructs~\cite{affrunti2019factor}: Understanding ($U=\frac{1}{2}(\mathrm{AL}+\mathrm{RF})$), Interpersonal Effectiveness ($IE=\frac{1}{2}(\mathrm{NJ}+\mathrm{WE})$), Collaboration ($C=\mathrm{RA}$), and Technical Appropriateness ($TA=\mathrm{SA}$). Each construct is aggregated over therapist turns as
\begin{equation}
S_k
=
Q_k
-
F_k
+
0.5\,\mathit{SP}_k,
\end{equation}
where $Q_k$ is the mean construct score, $F_k$ is the fraction of turns with non-positive scores, and $\mathit{SP}_k$ is the fraction of maximally positive turns. The session-level CTQ score is
\begin{equation}
R_{\text{CTQ}}(\tau)
=
0.35\,S_U
+
0.25\,S_{IE}
+
0.20\,S_C
+
0.20\,S_{TA}.
\end{equation}

\paragraph{SA-Gated Session Reward.}

Optimizing IR and CTQ using a simple additive reward encourages excessive symptom questioning at the expense of therapeutic quality. To mitigate this trade-off, we gate the IR reward using the session-level Situational Appropriateness (SA) score,
\begin{equation}
g
=
\alpha
+
(1-\alpha)
\sigma\!\bigl(
k(\overline{\mathrm{SA}}-\mathrm{SA}_0)
\bigr),
\end{equation}
where $\overline{\mathrm{SA}}$ is the session-level SA score, $\alpha=0.5$ is the minimum gate value, $k=1.0$ controls the gate slope, and $\mathrm{SA}_0=0.0$ is the inflection point.

The final session reward is
\begin{equation}
\begin{aligned}
R_{\text{multi}}
={}&
w_{\text{IR}}\,R_{\text{IR}}(\tau)\,g
+w_{\text{CTQ}}\,R_{\text{CTQ}}(\tau)
+B_{\text{early}} \\
&-P_{\text{rep}}
-P_{\text{len}}
-\lambda_{\text{sup}}F_{\text{sup}}.
\end{aligned}
\end{equation}
where $w_{\text{IR}}=1.0$, $w_{\text{CTQ}}=1.5$, and $\lambda_{\text{sup}}=0.05$. Here, $B_{\text{early}}$ rewards early completion of symptom elicitation, $P_{\text{rep}}$ penalizes repetitive therapist responses, $P_{\text{len}}$ penalizes excessively short or verbose responses, and $F_{\text{sup}}$ counts supervisor extraction failures. The reward is computed once at the end of each session.
\subsection{Policy Optimization}
\label{sec:rl}

We optimize both variants with Group Relative Policy
Optimization ~\cite{shao2024deepseekmathpushinglimitsmathematical}.
For each prompt (single-turn) or seed (multi-turn),
a group of rollouts is sampled and scored by the
corresponding reward; GRPO forms group-relative advantages, while KL regularization is applied against the SFT reference policy $\pi_{\text{ref}}$ for single-turn RL and the initial zero-shot policy for multi-turn RL. Single-turn
RL starts from $\pi_{\text{ref}}$; multi-turn RL is
trained separately, starting directly from the
zero-shot \bestmodel{} policy and proceeding through
successive rounds of gated multi-turn GRPO. To keep
multi-turn rollouts within the context budget, a
trajectory-preserving early-stop terminates a session
cleanly when its prompt would overflow, without
truncating dialogue history.

\section{Experiments and Results}
\label{sec:exp}

We compare \model{} against open-source and closed-source LLM baselines in both single-turn and multi-turn therapeutic dialogue settings. Single-turn evaluation measures alignment with reference therapist responses across the six CARE dimensions, while multi-turn evaluation assesses session-level therapeutic quality and symptom information acquisition in simulated psychotherapy interactions. Algorithmic pseudocode, reward derivations, and additional implementation details are provided in the supplementary material.

\paragraph{Baselines.}

We compare \model{} against closed-source models (GPT-5.2 and Gemini-3.1-Flash-Lite) and zero-shot and SFT variants of four open-source backbones (Llama-3.2-1B, \bestmodel{}, Ministral-8B, and Gemma-3-4B). For single-turn evaluation, each SFT model is further optimized using the CARE and reference-anchoring reward (Section~\ref{sec:reward-single}), denoted \model{} (single-turn RL). Multi-turn evaluation is restricted to \bestmodel{}, the only backbone with both single-turn and multi-turn RL checkpoints. We compare the Base, SFT, single-turn RL, and multi-turn RL models under two system prompts: a \emph{default} prompt and a \emph{structured assessment} prompt that guides systematic PHQ-9/GAD-7 symptom elicitation. All models use the same local context window, and SFT baselines are trained with the same supervised objective on \dataset{}.

\subsection{Evaluation Metrics}
\label{sec:eval_metrics}

Since CARE serves as both the optimization reward and one evaluation metric, we complement all CARE-based evaluations with independent metrics that are never optimized during training.

\textbf{Multi-turn evaluation.}
Session-level performance is evaluated using two complementary metrics: \emph{Information Retrieval} (IR), which measures the percentage of applicable PHQ-9/GAD-7 symptoms elicited during a session, and \emph{Clinical Therapeutic Quality} (CTQ; Section~\ref{sec:reward-multi}), which measures overall therapeutic quality. Both metrics are scored by an independent GPT-5.4-mini judge that is never used during training. On a 204-item blind validation against a human-level Claude annotator, GPT-5.4-mini achieves moderate IR agreement ($\kappa{=}0.573$, raw agreement 78.4\%); the frozen clinical supervisor (\supportmodel{}) used for training rewards shows fair agreement ($\kappa{=}0.340$, 67.0\%). To provide an additional evaluation of symptom elicitation, we also report IR estimated by the supervisor, which is independent of both the reward model and the external judge.

\textbf{Single-turn evaluation.}
Single-turn quality is measured using CARE RMSE, computed as the per-dimension root-mean-square error between the predicted CARE profile and the reference response. We additionally report CARE-independent lexical similarity metrics, including ROUGE-1/L, METEOR, and BERTScore-F1, to complement the CARE-based evaluation.

\textbf{Behavioral analysis.}
To characterize dialogue behavior independently of learned evaluators, we compute transcript-level statistics directly from generated sessions, including response length, question rate, lexical and trigram diversity, turn-to-turn repetition, and advice-phrase frequency.

Together, the external judge, frozen supervisor, CARE-independent lexical metrics, and grader-free behavioral statistics provide complementary evaluation signals beyond the optimization reward.

Statistical significance is assessed using paired Wilcoxon signed-rank tests on matched Reddit-derived sessions, together with bootstrap 95\% confidence intervals and Cohen's $d_z$ effect sizes.

Finally, we prepare a held-out set of sessions for blind evaluation by two independent licensed clinical psychologists using the IR and CTQ protocol described in Section~\ref{sec:reward-multi}.

\begin{table}[t]
\centering
\scriptsize
\setlength{\tabcolsep}{3pt}
\renewcommand{\arraystretch}{1.08}

\begin{adjustbox}{width=\columnwidth}
\begin{tabular}{llcccccc}
\toprule
& \textbf{Model} &
\textbf{R1}$\uparrow$ &
\textbf{RL}$\uparrow$ &
\textbf{BLEU}$\uparrow$ &
\textbf{MET}$\uparrow$ &
\textbf{BF1}$\uparrow$ &
\textbf{RMSE}$\downarrow$ \\
\midrule

\multirow{2}{*}{\textbf{ZS-C}}
& Gemini-3.1-FL & .147 & .106 & .005 & .191 & .722 & 1.197 \\
& GPT-5.2  & .140 & .098 & .004 & .191 & .719 & 1.154 \\

\midrule

\multirow{3}{*}{\textbf{ZS-O}}
& Llama-3.2-1B  & .152 & .113 & .007 & .179 & .720 & 1.249 \\
& Qwen3-4B-Instruct & .179 & .153 & .021 & .152 & .733 & .423 \\
& Ministral-8B  & .172 & .134 & .012 & .171 & .732 & 1.189 \\

\midrule

\multirow{4}{*}{\textbf{SFT}}
& Llama-3.2-1B  & .165 & .137 & .017 & .153 & .729 & 1.173 \\
& Qwen3-4B-Instruct & .180 & .155 & .020 & .153 & .733 & .425 \\
& Ministral-8B  & .182 & .154 & .024 & .175 & .736 & 1.168 \\
& Gemma-3-4B    & .123 & .086 & .007 & .189 & .710 & 1.230 \\

\midrule

\multirow{2}{*}{\textbf{ST-RL}}
& Llama-3.2-1B  & .187 & .151 & .015 & .189 & .739 & 1.146 \\
& Ministral-8B  & .139 & .115 & .010 & .137 & .716 & 1.148 \\

\midrule
\textbf{TAO(ST-RL)}
& \textbf{\bestmodel}
& \textbf{.199}
& \textbf{.170}
& \textbf{.030}
& \textbf{.193}
& \textbf{.748}
& \textbf{.410} \\

\midrule

& $\mathbf{\Delta_{Base}(\%)}$
& \textbf{+11.5}
& \textbf{+11.1}
& \textbf{+38.8}
& \textbf{+26.5}
& \textbf{+2.1}
& \textbf{$-3.2$} \\

\bottomrule
\end{tabular}
\end{adjustbox}

\caption{Single-turn therapeutic response generation results on \dataset{}. R1/RL denote ROUGE-1/L, MET denotes METEOR, BF1 denotes BERTScore-F1, and RMSE is computed using CARE. ZS-C and ZS-O denote zero-shot closed- and open-source models, respectively.}
\label{tab:main_results}
\end{table}


\begin{table}[t]
\centering
\scriptsize
\setlength{\tabcolsep}{3.0pt}
\renewcommand{\arraystretch}{1.15}
\begin{adjustbox}{width=\columnwidth}
\begin{tabular}{lcccccc}
\toprule
\textbf{Model} & \textbf{CTQ}$\uparrow$ & \textbf{IR \%}$\uparrow$ & \textbf{Und.}$\uparrow$ & \textbf{IE}$\uparrow$ & \textbf{Coll.}$\uparrow$ & \textbf{TA}$\uparrow$ \\
\midrule
\multicolumn{7}{l}{\textit{Closed-source (zero-shot, structured)}} \\
Gemini-3.1-Flash-Lite & 1.94 & 53.7 & 1.70 & 2.15 & 1.78 & 2.26 \\
GPT-5.2               & \textbf{2.03} & \textbf{93.1} & \textbf{2.03} & \textbf{2.28} & \textbf{1.39} & \textbf{2.39} \\
\midrule
\multicolumn{7}{l}{\textit{Open-source (\bestmodel{}, structured)}} \\
Base                        & 1.39{\scriptsize$\pm$0.12} & 65.3{\scriptsize$\pm$4.7} & 1.37 & 1.82 & 0.96 & 1.32 \\
SFT                         & $-$0.23{\scriptsize$\pm$0.13} & 66.3{\scriptsize$\pm$3.4} & $-$0.05 & $-$0.25 & $-$0.45 & $-$0.29 \\
\model{} (single-turn RL)   & $-$0.15{\scriptsize$\pm$0.09} & 58.5{\scriptsize$\pm$5.5} & 0.32 & $-$0.64 & $-$0.84 & 0.30 \\
\textbf{\model{} (multi-turn RL)} & 1.46{\scriptsize$\pm$0.10} & \textbf{87.0}{\scriptsize$\pm$5.1} & 1.43 & 1.86 & 1.07 & 1.39 \\
\bottomrule
\end{tabular}
\end{adjustbox}
\caption{Multi-turn session-level evaluation on held-out Reddit anxiety and depression seeds ($n{=}30$, 15 each type). CTQ denotes the composite therapeutic quality score and IR measures PHQ-9/GAD-7 symptom coverage. Evaluated by an independent GPT-5.4-mini judge.}
\label{tab:multi_turn}
\end{table}


\begin{table}[t]
\centering
\scriptsize
\setlength{\tabcolsep}{3.0pt}
\renewcommand{\arraystretch}{1.15}
\begin{adjustbox}{width=\columnwidth}
\begin{tabular}{lccccccc}
\toprule
\textbf{Comparison} & \textbf{CTQ $\Delta$} & \textbf{95\% CI} & \textbf{$d_z$} & \textbf{$p$} & \textbf{IR $\Delta$} & \textbf{95\% CI} & \textbf{$p$} \\
\midrule
Base $\to$ SFT       & $-$1.62 & [$-$1.74, $-$1.50] & $-$4.75 & $<$0.001 & +1.0  & [$-$8.5, +10.0] & 0.637 \\
Base $\to$ ST-RL     & $-$1.55 & [$-$1.64, $-$1.46] & $-$6.13 & $<$0.001 & $-$6.8 & [$-$16.8, +2.7] & 0.229 \\
Base $\to$ MT-RL     & +0.06  & [$-$0.03, +0.16]   & +0.25  & 0.170    & \textbf{+21.7} & [+13.0, +30.0] & \textbf{$<$0.001} \\
SFT $\to$ MT-RL      & +1.68  & [+1.58, +1.79]     & +5.80  & $<$0.001 & +20.7 & [+9.8, +32.1]  & 0.003 \\
\bottomrule
\end{tabular}
\end{adjustbox}
\caption{Paired Wilcoxon signed-rank tests on held-out Reddit sessions ($n{=}30$). CTQ $\Delta$ in points, IR $\Delta$ in percentage points. 95\% CIs from 10,000 bootstrap resamples; $d_z$ = Cohen's paired effect size. Evaluated by an independent GPT-5.4-mini judge.}
\label{tab:sig_mt}
\end{table}

\paragraph{\bf Performance Comparison.}
Table~\ref{tab:main_results} reports single-turn results. Among zero-shot baselines, Qwen3-4B-Instruct achieves the strongest therapeutic alignment across CARE RMSE while remaining competitive on lexical metrics. Supervised fine-tuning consistently improves lexical similarity but yields only modest gains in CARE alignment. Applying response-level RL further improves both therapeutic alignment and lexical quality across all backbones, demonstrating that the CARE-based reward effectively optimizes local therapist responses.

Table~\ref{tab:multi_turn} presents session-level evaluation. All models are evaluated on session-level therapeutic quality (CTQ) and symptom coverage (IR). Despite this stronger prompting baseline, SFT slightly improves IR but significantly reduces CTQ, indicating that optimizing reference imitation alone does not preserve overall therapeutic quality. Response-level RL further degrades both IR and CTQ, suggesting that optimizing individual responses does not translate to effective long-horizon therapeutic behavior. In contrast, multi-turn \model{} improves IR to $87.0\%$ (+21.7 percentage points over the Base model) with no statistically significant difference in CTQ from the Base model, outperforming Gemini-3.1-Flash-Lite on symptom elicitation and narrowing the gap to GPT-5.2 despite using a substantially smaller 4B open-source model. As confirmed by the paired Wilcoxon signed-rank tests in Table~\ref{tab:sig_mt}, the IR improvement is statistically significant ($p<0.001$), while the CTQ difference from the Base model is not statistically significant ($p=0.170$). In contrast, the CTQ degradations observed for both SFT and single-turn RL are statistically significant ($p<0.001$), supporting the importance of session-level optimization.

\section{Analysis}

\begin{table}[t]
\centering
\scriptsize
\setlength{\tabcolsep}{5.5pt}
\renewcommand{\arraystretch}{1.03}
\begin{tabular}{lcccccc}
\toprule
\textbf{Setting} & \textbf{NJ} & \textbf{WE} & \textbf{RA} & \textbf{AL} & \textbf{RF} & \textbf{SA} \\
\midrule
Base & 0.297 & 0.394 & 0.377 & 0.348 & 0.260 & 0.708 \\
SFT & 0.294 & 0.396 & 0.379 & 0.351 & 0.264 & 0.711 \\
\textbf{\model{} (ST-RL)} & \textbf{0.292} & \textbf{0.360} & \textbf{0.369} & \textbf{0.289} & \textbf{0.238} & \textbf{0.718} \\
\bottomrule
\end{tabular}
\caption{Per-dimension CARE RMSE on the \texttt{care\_v2} benchmark for Qwen3-4B-Instruct, the only backbone with a completed single-turn RL run evaluated using the \texttt{care\_v2} reward model. Lower values indicate better therapeutic alignment.}
\label{tab:per_dim_l2}
\end{table}

\paragraph{\bf Quantitative Analysis.}
\label{sec:singleTurnAnalysis}

Table~\ref{tab:per_dim_l2} reports the per-dimension RMSE. Across all training, \textit{Situational Appropriateness} (SA) remains the most challenging dimension, exhibiting the highest prediction error and showing minimal improvement with response-level RL. In contrast, \textit{Reflecting Feelings} achieves the lowest error, with further gains after RL optimization. Compared with SFT, single-turn \model{} reduces RMSE in five of the six CARE dimensions, with the largest improvements in \textit{Active Listening} and \textit{Warmth \& Encouragement}. These results suggest that response-level optimization improves local therapeutic behaviors but is less effective for skills that depend on longer conversational context. To better understand the behavioral differences between response-level and session-level optimization, we analyze grader-free transcript statistics. Compared with the base model, multi-turn \model{} generates longer, more lexically diverse, and less repetitive responses, consistent with a \emph{validate-then-explore} strategy that balances empathetic reflection with progressive symptom elicitation rather than repeatedly probing the same topic.

\paragraph{\bf Qualitative Analysis and Error Analysis.}
\label{sec:qualitativeAnalysis}

Matched-session analysis using identical Reddit-derived patient seeds provides insight into the behavioral differences between the models. While the base model remains anchored to the initially disclosed symptom throughout the conversation, \model{} consistently follows a \emph{validate-then-explore} strategy: it briefly acknowledges the patient's concerns before transitioning to previously unexplored PHQ-9/GAD-7 symptom domains. This behavior substantially improves symptom coverage (52.9--82.4\% versus 0--17.6\%) while producing more focused responses, demonstrating that reinforcement learning improves the structure of therapeutic conversations.

Error analysis nevertheless reveals important limitations. All models, including \model{}, occasionally under-explore safety-critical disclosures such as explicit suicidal ideation, indicating that reliable crisis management remains an open challenge. Furthermore, our results show that response-level optimization alone is insufficient for learning effective therapeutic behavior. Although supervised fine-tuning and single-turn reinforcement learning achieve competitive response-level performance, neither improves information retrieval over complete sessions, while both substantially reduce overall therapeutic quality (Table~\ref{tab:multi_turn}). These findings reinforce our central hypothesis that therapeutic alignment should be optimized at the session level rather than through isolated therapist responses.

\subsection{Expert Assessment}
\label{sec:expert_assessment}

\begin{figure}[t]
    \centering
    \includegraphics[width=\columnwidth]{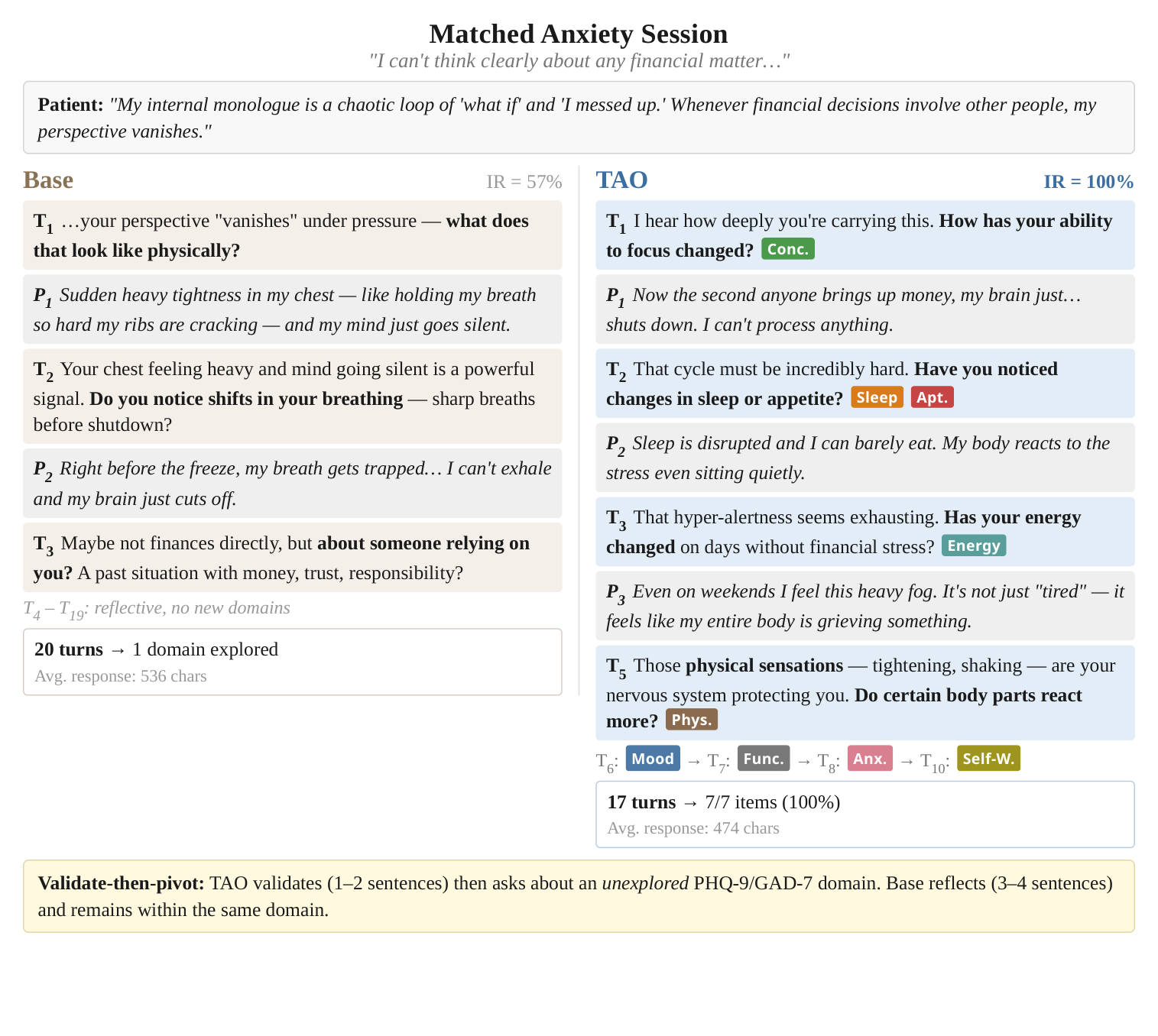}
    \caption{Example anxiety session from the expert evaluation. \model{} achieves complete symptom coverage (IR = 100\%) in fewer turns (17 vs.\ 20) than the base model. Additional examples are provided in the supplementary material.}
    \label{fig:expert_example}
\end{figure}

We further conduct a blind expert assessment using two independent clinical psychologists, neither of whom participated in data annotation, reward design, or model development. Each psychologist independently evaluates 10 matched Base--\model{} session pairs (5 anxiety and 5 depression) generated from identical Reddit-derived patient seeds using the clinical rubric described in Section~\ref{sec:reward-multi}. Therapist responses are rated along the six CARE dimensions, which are aggregated into the four CTQ constructs and the overall CTQ score, while symptom elicitation is measured using PHQ-9/GAD-7 information retrieval.

The expert assessment consistently favors \model{} over the base model, with both psychologists reporting improvements in therapeutic quality and symptom elicitation across the majority of evaluated sessions. The largest improvements are observed in \emph{Technical Appropriateness}, indicating that session-level reinforcement learning primarily improves the timing and sequencing of therapeutic interventions while preserving interpersonal quality. Agreement between the two psychologists is moderate to strong, with ICC(2,1) scores of 0.524 (CTQ) and 0.583 (IR). They agree on the direction of the Base--\model{} comparison in 80\% of sessions for CTQ and 70\% for IR, with Pearson correlations of 0.791 ($p<0.001$) and 0.658 ($p=0.002$), respectively. Figure~\ref{fig:expert_example} presents one representative session pair, while the remaining examples are provided in the supplementary material.

\section{Conclusion}

We presented \model{}, a session-level reinforcement learning framework for therapeutic dialogue. Our experiments show that optimizing individual therapist responses alone does not improve overall therapeutic conversations, whereas multi-turn optimization substantially improves symptom elicitation without a statistically significant difference in CTQ from the Base model. These findings highlight the importance of optimizing complete therapist--patient interactions for building reliable mental-health dialogue systems. Importantly, \model{} is designed to support therapeutically aligned information gathering rather than provide clinical advice or replace professional mental-health care.

\section*{Ethics Statement}

This study uses the existing HOPE/FAITH-M dataset, which was cleaned and prepared for the experiments in this work. The study does not introduce a newly collected clinical dataset. The Reddit-based component was curated from mental-health discussions on r/Anxiety and r/depression. These data sources provide useful material for studying therapeutic dialogue, but they may not represent the diversity of real-world clinical populations and experiences. Furthermore, the framework focuses on a limited set of therapeutic competencies and does not fully capture broader aspects of clinical practice, such as cultural competence, trauma-informed care, and crisis assessment and intervention. The use of simulated interactions and automated evaluation also limits the extent to which the findings can be generalized to real therapeutic settings. Therefore, the framework is intended for research and evaluation purposes, not as a replacement for professional mental-health care. Any real-world application would require appropriate clinical oversight and safety safeguards.

\section*{Acknowledgements}

The authors acknowledge the support of the Infosys Foundation through CAI at IIIT-Delhi.

\bibliography{custom}

\end{document}